# DraftForge: Dimensioned Engineering Drawings to CadQuery

Siddhartha Datta

## Abstract

Mechanical parts are still often specified by 2D engineering drawings, and turning a drawing back into a CAD model is slow, skilled work. Learning this task needs drawings paired with the models they define, and such pairs are scarce. We present DraftForge, a synthetic dataset of 24,457 multi-view engineering drawings (22,171 clean, 2,186 restyled, and 100 bonus `extra` drawings) covering 18,476 parts across 20 mechanical part families (plates, stepped discs, shafts, fasteners, pins, clevises, keys, bearing housings, levers, linkages, connecting rods, master rods, and knobs), each paired with an executable CadQuery script. The drawings are complete sheets: orthographic views in first or third angle projection, sections, details and broken views where needed, dimensions, hole, thread and spline callouts, and usually a border and title block. The main design choice is that each script is written *from its drawing*: every value in the script is a number printed on the sheet, or an expression over printed numbers. The same part can be dimensioned in many correct ways, and its scripts differ accordingly, so a model must read the drawing rather than memorize one dimensioning pattern. A `dirty` subset of 2,186 restyled drawings (colors, fonts, blueprint styles, paper grime, scan-like shifts and tilts) tests robustness to real-world appearance. We describe the data, the checks that tie each drawing to its script, and the benchmark setup.

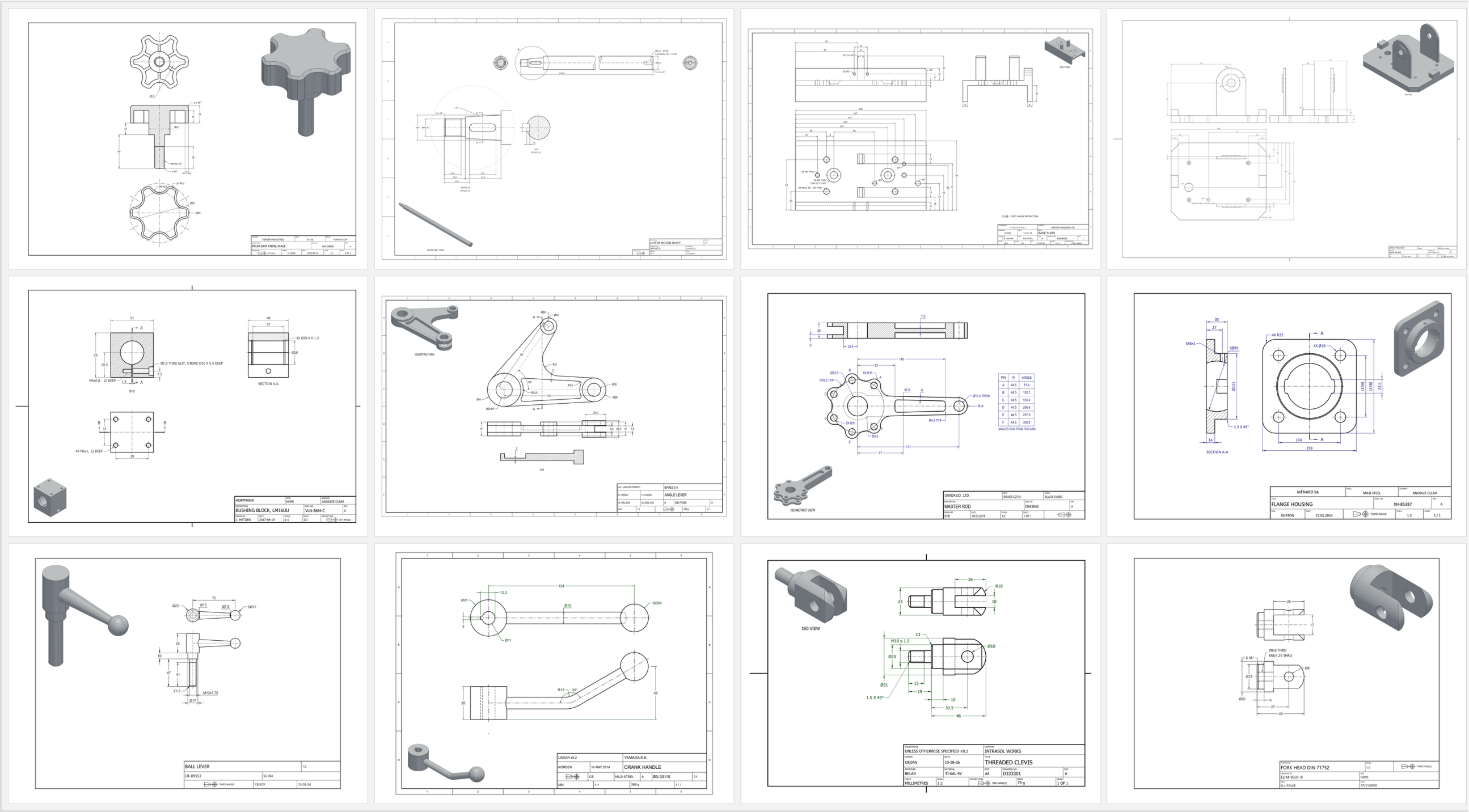

**Figure 1.** Sample DraftForge drawings from different part families.

# 1. Introduction

A large share of mechanical design still lives in 2D drawings: legacy archives, supplier documents, scans and prints. A drawing is a precise specification. Its views, dimensions and callouts together define one solid. Reading it into a parametric CAD model is routine work for a trained designer, but it is slow, and the skill does not transfer easily to software. Unlike natural photos, engineering drawings are sparse, high-resolution, metric specifications where thin lines alias under standard ViT patching, small callouts blur, empty whitespace wastes tokens, and models must bind arrows and witness lines across orthographic views. Specialized VLM approaches (such as active zoom-and-crop, vector representations, or detector-assisted grounding) are likely needed, yet remain scarce largely due to the lack of public paired training data.

Learning-based CAD generation has mostly started from 3D shapes, point clouds, sketches or text [DeepCAD, 2105.09492; F360, 2010.02392; SketchGraphs, 2007.08506; Text2CAD, 2409.17106; CAD-Recode, 2412.14042]. This ignores a real-world need: reconstructing CAD parts from engineering drawings, often legacy and on old pieces of paper. Work on drawings has mostly targeted pieces of the problem, such as reading dimension text or detecting symbols [eDOCr, 2023; 2411.03707; From Drawings to Decisions, 2506.17374]. Public drawing data remains scarce (see Related Work) or has relied on proprietary company archives (such as furniture or cabinetry collections [CAD2Program, 2412.11892]) that cannot be shared. What is missing is public training data where a full, dimensioned drawing is paired with the parametric CAD model it defines.

Synthetic data is a natural fit, though generating good drawings is not straightforward. Generative image models cannot enforce exact metric geometry or consistent dimension semantics. Commercial CAD software can auto-dimension arbitrary parts, but general-purpose auto-dimensioning fails on complex geometry precisely because it must handle everything. Instead, DraftForge generates parts by family, and each family carries domain drafting knowledge—how to dimension its features, which views to show, and when to add sections or detail views.

Even with good drawings, a naive drawing-to-script pairing has a subtle nuance. A part can be dimensioned in many correct ways: a hole can be located from the leftmost edge, from another hole, or from a tangent edge, in chain or baseline style. The hole's left, center or right may be dimensioned. If the target script always uses the same canonical parameters, a model can only learn to guess them; the numbers it needs are often not on the sheet at all. DraftForge avoids this by writing each target script directly from its drawing. A chain-dimensioned drawing yields `hole2_x = hole1_x + 35`; a baseline drawing of the same part yields `hole2_x = 55` (see Figure 2).

Contributions:

1. **Data.** 24,457 drawings (22,171 clean, 2,186 dirty, plus 100 bonus `extra` drawings) of 18,476 parts across 20 mechanical part families, with SVG and raster drawings, scripts (plus alternate naming/comment variants), and dense labels: views, dimension text boxes, arrow tips, and the script variables each annotation feeds.
2. **As-read scripts.** Each script is derived from the numbers printed on its drawing. A check during generation verifies that every script variable is derived from printed numbers, exactly.

3. **Dirty drawings.** 2,186 restyled copies of clean drawings for testing robustness on degraded or scanned documents.

## 2. Related work

**CAD datasets and code as CAD.** ABC [ABC, 1812.06216] collects a million B-rep models from Onshape. DeepCAD [DeepCAD, 2105.09492] and the Fusion 360 Gallery [F360, 2010.02392] provide sketch-and-extrude construction sequences, and SketchGraphs [2007.08506] covers constrained 2D sketches. Later work generates CAD from text [Text2CAD, 2409.17106] or point clouds [CAD-Recode, 2412.14042], and increasingly targets executable CadQuery code [CADCodeVerify, 2410.05340; CAD-Coder, 2505.14646; cadrille, 2505.22914]. A script can be run, checked and edited, so we use CadQuery as well. CAD-Recode trains on a million procedurally generated programs, and BenchCAD [2605.10865] builds 17,900 programs from 106 industrial part families. Like DraftForge, both are procedural, but they pair programs with point clouds or renders, not with drawings.

**Drawings to CAD.** Reconstruction from orthographic views has moved from line-drawing benchmarks [SPARE3D, 2003.14034] to learned models. PlankAssembly [2308.05744] and CAD2Program [2412.11892] reconstruct cabinets from three views. Drawing2CAD [2508.18733] maps vector drawings of 161K DeepCAD models to operation sequences, and OrthoLatentCAD [2611.28646] does the same for hand-drawn views. None of these inputs carries dimensions. Ortho2CAD [2607.08891] generates over a million raster drawings of public CAD models with bounding-box dimensions only, and hand-dimensions 100 more for testing. CADExpert [CME-CAD, 2512.23333] annotates 17,299 random CadQuery parts with dimensions (about three per model, as counted by [OmniMech, 2608.05539]). IterCAD [2606.13368] drafts its drawings with SolidWorks automatic dimensioning, and BlueCAD-30K [Blueprint2CAD, 2611.02433] places about two dimensions per view on Zero-to-CAD models. Drawing-Recode [2607.27558] is closest to our aim of reading the numbers: it grounds recognized dimension text to geometry, on drawings derived from DeepCAD. In all of these, the shapes are sketch-and-extrude models or random blocks, and the dimensions come from a bounding box or a general-purpose drafting tool. Commercial CAD systems must dimension any part, and their automatic dimensioning is poor on complex ones; PySWBench [2611.40526], for example, has people verify the dimensions its agent adds. DraftForge instead dimensions each part family with its own schemes (baseline, chain, mixed, from tangent edges) and adds sections, details and thread callouts where the part needs them.

**Real dimensioned drawings.** Drawings dimensioned by people are scarce in public. OmniMech [2608.05539] collects 251K SolidWorks drawings, with 15.6 dimensions on average, from public model repositories, and releases a gated 5K subset. Public drawing → CAD benchmarks—such as Parametric CAD Bench [2611.02659], CADGenBench [HF HuggingAI4Engineering/cadgenbench-data], PySWBench [2611.40526] and RealCADBench [2609.03773]—typically contain tens to a few hundred drawings, and some lack paired parametric CAD models (providing only evaluation fixtures or B-reps). These are useful test sets but too small to train on. Larger real collections are usually private because drawings belong to the companies that make them: CAD2Program's 368K cabinet drawings come from an interior-design platform, the Florence-2 GD&T study [2411.03707] uses 400 expert-annotated drawings, and several architectural studies state that their drawings are proprietary [2607.18997; 2609.24565]. More broadly, public CAD corpora are predominantly B-rep (e.g., ABC), and automatically recovering clean parametric histories or well-dimensioned drawings from B-reps remains unsolved.

**Drawing understanding.** Other work reads drawings without reconstructing a solid. eDOCr [eDOCr, 2023] and later VLM pipelines [2411.03707; From Drawings to Decisions, 2506.17374] extract dimensions, tolerances and GD&T frames, and MechVQA [2605.30794] asks questions about 3.3K real part and assembly drawings. Raster line drawings can also be vectorized [Deep Vectorization, 2003.05471]. Our labels link every dimension's text box to the script variables it defines, so they also support such reading tasks.

**Architecture and civil drawings.** Floor plans and building drawings have their own datasets, for room and symbol parsing [CubiCasa5K, 1904.01920; FloorPlanCAD, 2105.07147; ArchCAD-400K, 2503.22346] and for question answering [AECV-Bench, 2601.04819; DrawingVQA, 2607.15418; CivilCADBench, 2611.28853]. Their drawings follow building conventions rather than mechanical drafting, and the target is a layout or an answer, not a solid model.

# 3. The data

## 3.1 What a drawing contains

Each drawing is a complete multi-view sheet:

- orthographic views in first or third angle projection; sections, detail views and broken views where the part needs them; sometimes a shaded isometric inset in free sheet space;
- linear, diameter, radius and angle dimensions; hole callouts (`4X Ø8`), counterbores, thread callouts (`M12x1.75`), spline callouts;
- usually a border and title block on an ISO A-series or ANSI sheet at a standard scale. 10% of rows are bare drawings without sheet, simulating cropped scans or images; the part is still fully defined by its dimensions.

Drawings broadly follow ISO drafting conventions (such as ISO 128 for views and line types, ISO 129-1 for dimensioning, ISO 6410 for threads, and ISO 6413 for splines), while intentionally including non-standard layouts, borderless sheets, and occasional drafting quirks to reflect legacy archives and niche shop conventions (see Figure 1).

## 3.2 Part families

Parts are labeled `typical` (proportions typical of the family; it could be a real part) or `random` (a valid solid with a procedural mix of features). Proportions and feature combinations were informed by public mechanical reference catalogs and standards, without copying any specific product, standard table, or third-party CAD model. About 20% of parts in `all` (3,695) have a second drawing, dimensioned and laid out differently. An additional `extra` config includes 100 non-standard retro sci-fi raygun drawings with colored isometric insets (`test` split only) as a bonus challenge.

| family | buckets | parts | what |
|---|---|---|---|
| plate | 5 | 2,700 | holes, patterns, slots, counterbores, taps, fillets, chamfers, lugs, uprights, towers, gussets |
| disc | 1 | 100 | stepped round plates with a bolt circle |
| shaft | 2 | 3,500 | bars and tubes: steps, threads, keyways, grooves, flats, cross holes, cone ends |
| square_nut | 1 | 1,000 | square, thin, chamfered, T and slot nuts |
| wingnut | 1 | 976 | DIN 315 style, US type A, low profile |
| hexnut | 2 | 900 | plain, cap, castle and flanged hex nuts |
| locknut | 1 | 300 | nylon-insert and all-metal self-locking nuts |
| eyebolt | 1 | 200 | DIN 444 style eye bolts (ring and ball eye) |
| pin | 1 | 500 | dowel, clevis and headed pins with grooves, taps, cross holes |
| clevis | 1 | 500 | fork clevises with pin holes, shanks, flats and threads |
| key | 1 | 800 | parallel, Woodruff, gib-head and taper keys with holes and chamfers |
| pillowblock | 1 | 800 | pillow block bearing housings with mounting slots, ribs, grease ports |
| flangehousing | 1 | 700 | oval, square and round flanged bearing housings |
| linearblock | 1 | 700 | linear bearing / rail blocks with tapped mounts, recesses, reliefs |
| lever | 3 | 800 | crank arm, hand, and multi-arm star levers / handwheels |
| link | 3 | 600 | flat link plates, contoured two-eye links, and bar links |
| conrod | 1 | 800 | connecting rods (plain and split big ends, landing fillets) |
| graphlink | 3 | 1,200 | multi-eye graph linkages with windows, ribs and forks |
| masterrod | 1 | 600 | radial-engine master connecting rods with knuckle-pin ears |
| knob | 1 | 800 | control knobs (7 head styles × 4 shaft mounts, ribs, flutes) |
| **total (`all`)** | **32** | **18,476** | **22,171 clean drawings (incl. 3,695 second drawings) + 2,186 dirty** |

### 3.3 Modeling conventions

Units are millimetres. Because there is no open-source standard for parametric feature trees, executable scripting (CadQuery) serves as a practical stand-in despite known topological-selection fragility (edge and vertex picking).

Threads are cosmetic, as in standard CAD practice (SolidWorks, Inventor, Fusion): external threads are modeled at the major diameter and tapped holes at the tap-drill diameter, with no helix. Standard subtractive and forming processes use dedicated tooling (taps, dies, hobs, broaches) rather than B-rep thread geometry, so cosmetic modeling matches industrial practice. The thread spec (size, pitch, length or depth) is in the script variables, the labels and the drawing callout.

Involute splines (DIN 5480, e.g. `W 30x2x14`) are cosmetic too: modeled at the reference diameter, with module and tooth count in the variables and the callout. Straight-sided splines (ISO 14, e.g. `6x23x26`) are modeled with real teeth. Both are drawn by the ISO 6413 convention: no teeth in the view along the axis, the major diameter as a thick line, the minor as a thin line, and a thick line where the spline ends.

## 3.4 Row format

Each row holds the raster image (PNG for clean rows, JPEG for dirty rows), the SVG, the canonical as-read `script`, a `script_variant` using an alternate variable-naming scheme and comment wording (omitted in `extra`), and a JSON `meta` with: the script variables and values; the solid's volume and bounding box (to check a predicted script without the reference); projection, views with pixel boxes and scale; every annotation with its text, value, text box, arrow tips, kind and the variables it feeds; sheet and title block boxes; and for dirty rows, what was restyled. Full schema details are documented on the Hugging Face dataset card (https://huggingface.co/datasets/dattasid/draftforge-cad-engineering-drawings).

# 4. How drawings and scripts are made

At a high level, each part family has its own generator that owns the part grammar, validity rules, dimensioning schemes, and view selection. Generation follows five stages: (1) sample a valid parametric part; (2) select the features to dimension and sample a valid dimensioning scheme (e.g., baseline, chain, tangent, or mixed) along with any needed section or detail views; (3) derive the as-read script from the chosen dimensions; (4) project hidden-line views directly from that script; and (5) lay out annotations to keep text collision-free for readability. Rather than forcing crowded sheets, candidates with unresolved layout collisions are discarded; complex parts are retained by trying alternative dimensioning schemes rather than filtered out.

## 4.1 Parts

Each family has a parametric part model with ranges and rules that keep parts plausible: for example, minimum wall thickness, minimum distance between features, fillets kept clear of each other, no thin necks, no sharp corners on connecting rods, and fastener and thread sizes from standard series. Parts are meant for drawing-to-CAD learning rather than engineering use; while geometric validity and basic manufacturability heuristics are enforced, functional fitness is not guaranteed.

## 4.2 Views

Views are hidden-line projections of the actual solid built by the row's script, so view lines match the model by construction. View choice depends on the family and the part: for example, a plate gets top + front, often a side view; a shaft gets a length view, with sections and details where features need them; long parts get broken views.

## 4.3 Dimensioning

Dimensions are chosen by a scheme: baseline, chain, tangent (to a hole edge) or mixed. Hole patterns get one callout, symmetric features may use symmetric dimensions, and features alike on both ends of a part may be dimensioned once with a note. Dimensions are then placed automatically so that text stays collision-free for easy readability.

## 4.4 The as-read script

A CAD engineer derives coordinates directly from the drawn numbers. The model's script should do the same.

Baseline

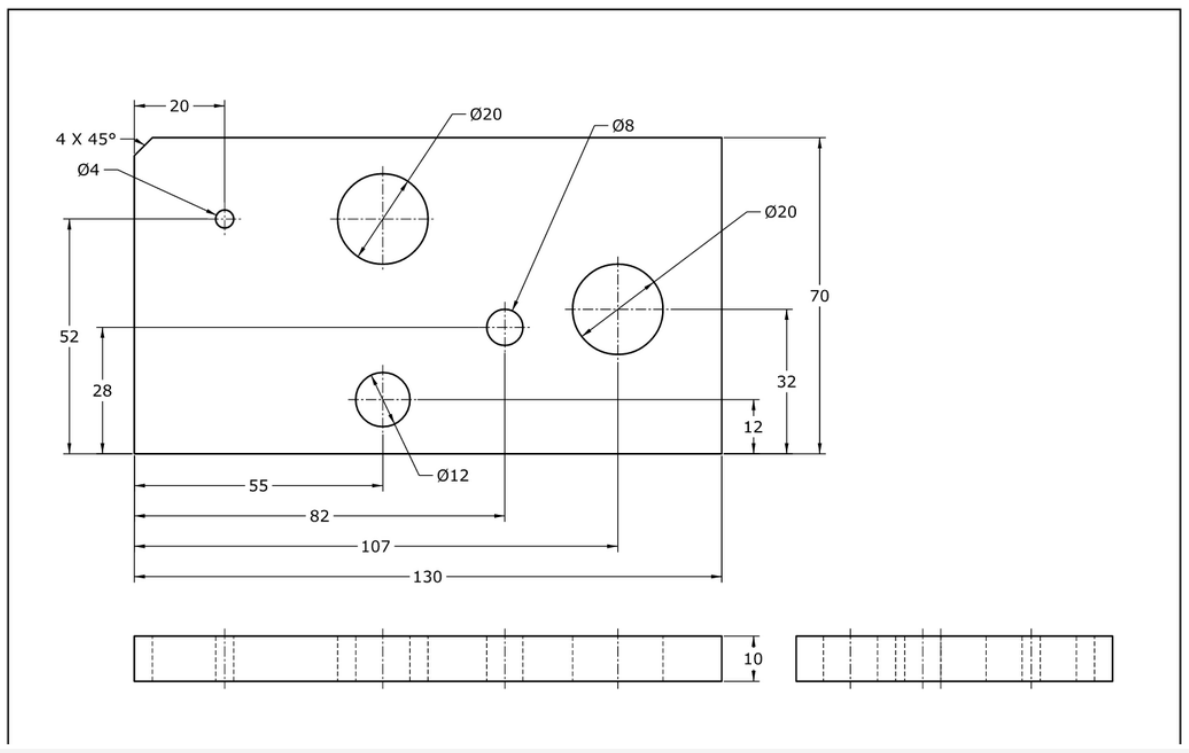

```
hole1_x = 20                hole1_y = 52
hole2_x = 55                hole2_y = 12
hole3_x = 55                hole3_y = 52
hole4_x = 82                hole4_y = 28
hole5_x = 107               hole5_y = 32
```

Chain

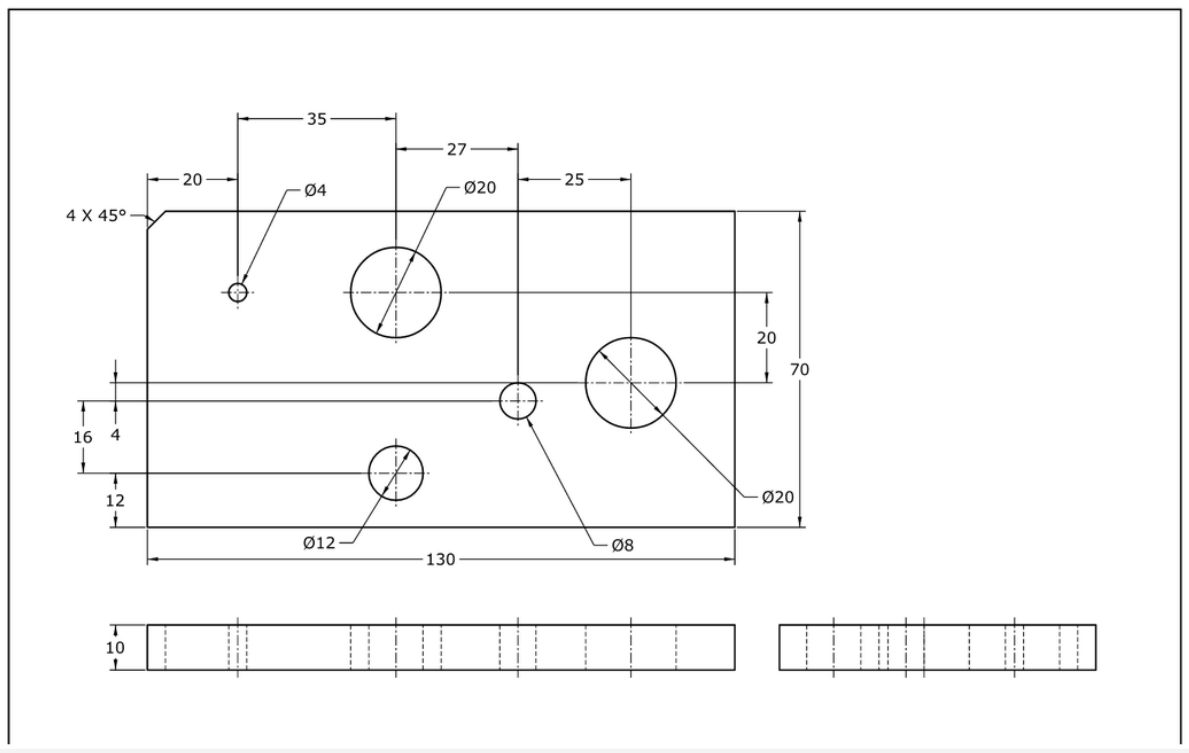

```
hole1_x = 20                hole2_x = hole1_x + 35
hole2_y = 12                hole3_x = hole1_x + 35
hole4_x = hole3_x + 27      hole4_y = hole2_y + 16
hole5_x = hole4_x + 25      hole5_y = hole4_y + 4
hole1_y = hole5_y + 20      hole3_y = hole5_y + 20
```

Tangent (edge of hole)

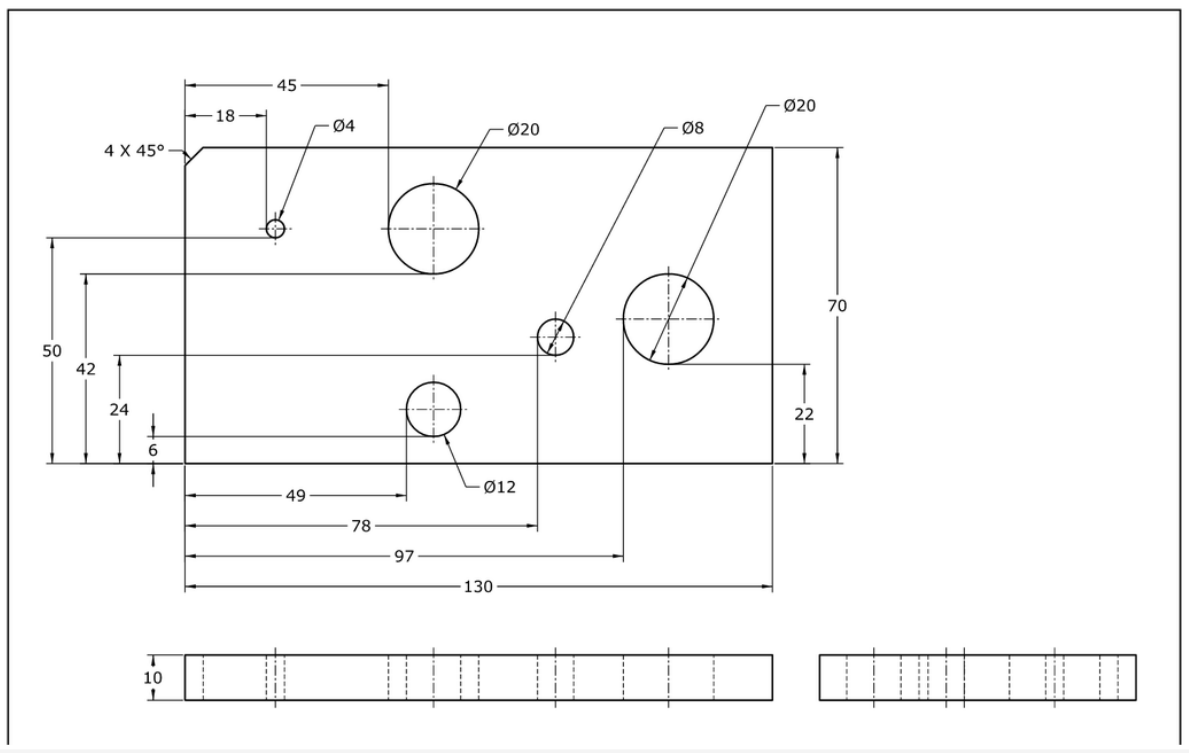

```
hole1_x = 18 + hole1_d / 2  hole1_y = 50 + hole1_d / 2
hole2_x = 49 + hole2_d / 2  hole2_y = 6 + hole2_d / 2
hole3_x = 45 + hole3_d / 2  hole3_y = 42 + hole3_d / 2
hole4_x = 78 + hole4_d / 2  hole4_y = 24 + hole4_d / 2
hole5_x = 97 + hole5_d / 2  hole5_y = 22 + hole5_d / 2
```

Mixed

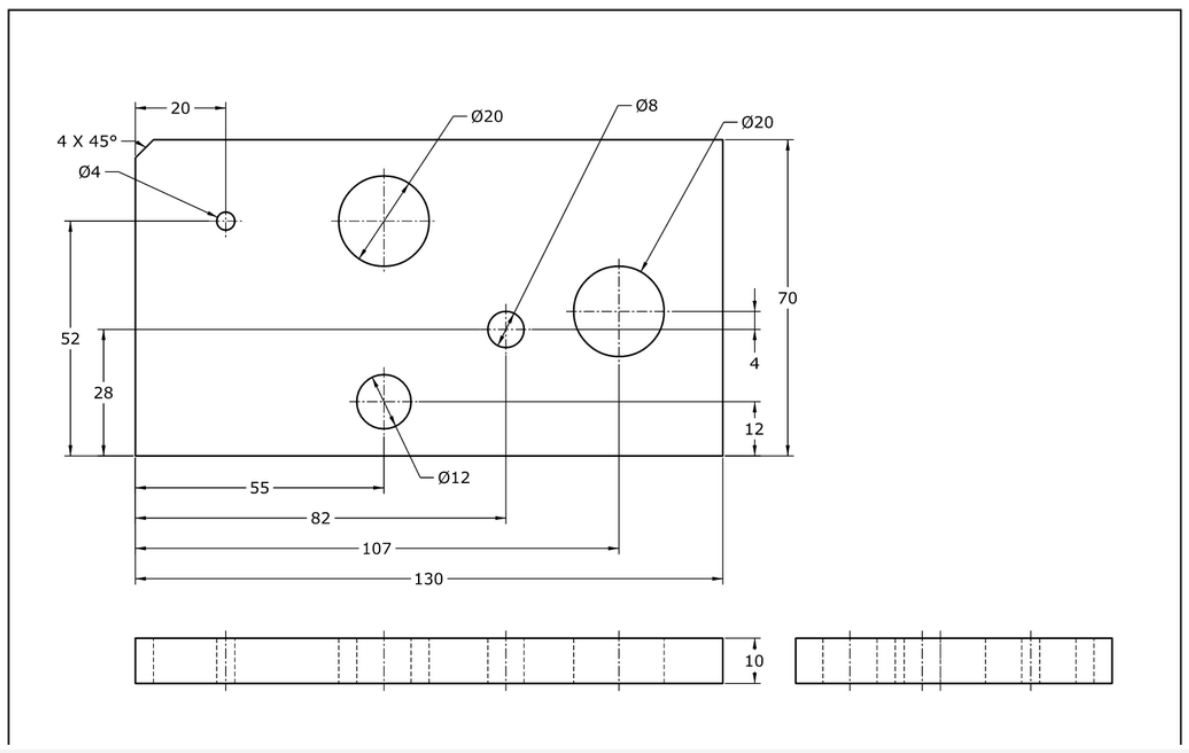

```
hole1_x = 20                hole1_y = 52
hole2_x = 55                hole2_y = 12
hole3_x = 55                hole3_y = 52
hole4_x = 82                hole4_y = 28
hole5_x = 107               hole5_y = hole4_y + 4
```

**Figure 2.** One plate dimensioned four ways. All four scripts differ; all build the same solid.

Each script mirrors that reading order: the variable definitions and comments expose the step-by-step arithmetic derivation from printed numbers to model parameters, acting as light chain-of-thought hints that an LLM can also expand into full explanations for SFT or hint-guided self-distillation.

Every script variable is written as a derivation over the drawing's printed numbers:

| scheme | `hole2_x` | `hole1_y` |
| --- | --- | --- |
| baseline | `55` | `52` |
| chain | `hole1_x + 35` | `hole5_y + 20` |
| tangent | `49 + hole2_d / 2` | `50 + hole1_d / 2` |

## 4.5 Dirty drawings

A common real-world use case is interpreting legacy drawings made before modern CAD standards—paper sheets that were printed, stained, water-damaged, or scanned at a slight skew.

To simulate this, a finished drawing can be restyled after the fact: line colors and weights, fonts, blueprint and color styles, paper grime (coffee, dust, water, stripes) that may obscure information, shifted views, and small rotations of at most ±2°. Boxes and points in the labels follow moves and rotations; text boxes are approximate after a font change. Each dirty row shares its clean row's part and split.

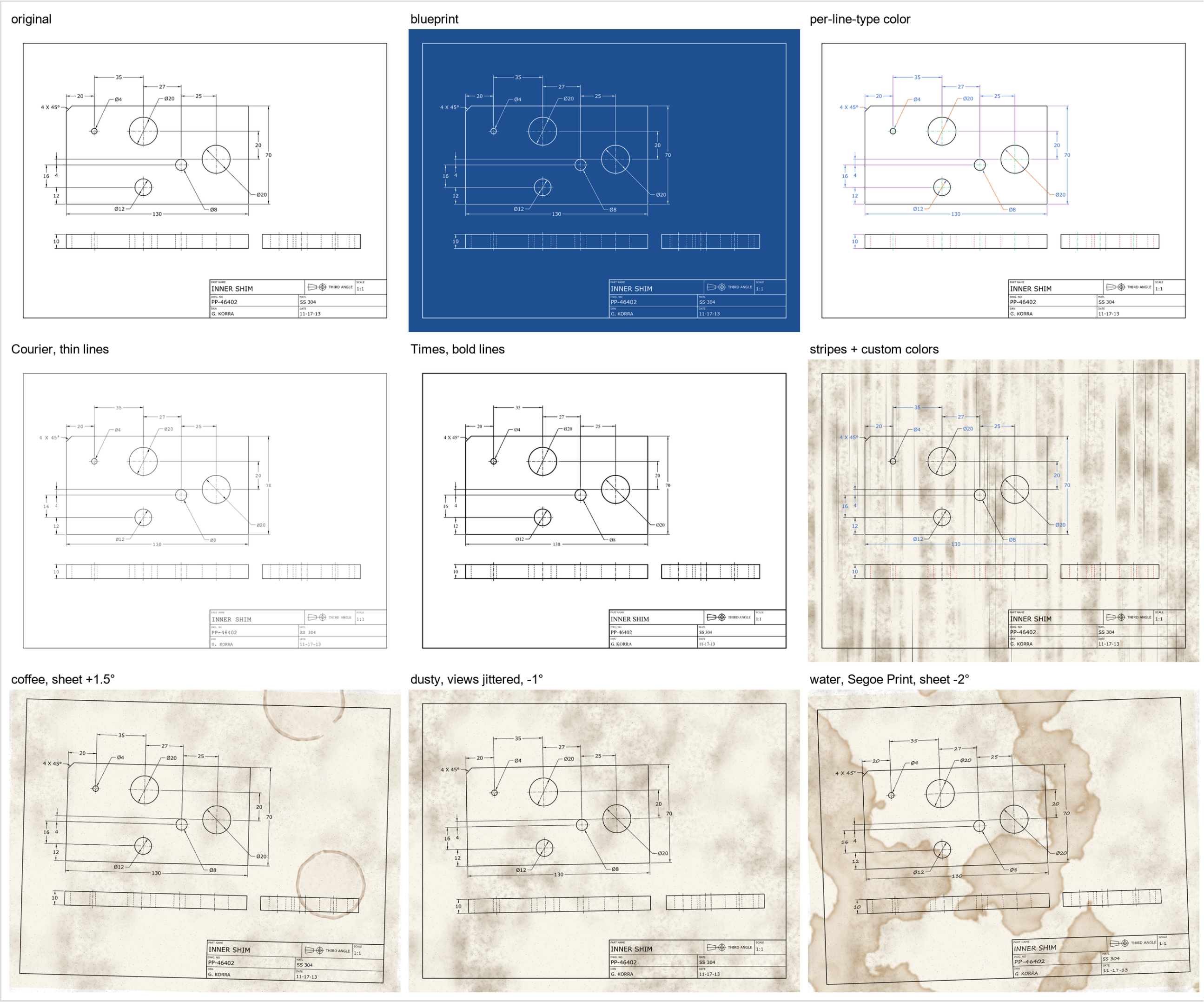

**Figure 3.** Same drawing, eight restyles.

# 5. Verification

**Every variable comes from the drawing (all rows).** During generation, each drawing is checked before it is kept:

- each number used in a derivation appears literally in its printed text, as printed (so a value rounded on the sheet fails);
- no dimension is duplicated or over-constrained (by construction, each derived parameter references a single dimension chain);
- every script variable has a derivation, and evaluating all derivations from the printed numbers gives the script's values to within $10^{-6}$;
- text boxes do not intersect other text or drawing lines.

A drawing that fails any check is dropped.

**Views match the solid (by construction).** Every view is a hidden-line projection rendered directly from the CadQuery script shipped in that row, so the drawing lines and the executable model match by construction.

**Visual review.** The author reviewed several thousand drawings during development, mainly for plausible parts, correct drawing conventions and layout problems. This review was informal and is not a measured error rate.

**Manual reconstruction.** An independent draftsman reconstruction study (rebuilding sampled parts in CAD from the drawings alone) is underway and will be reported in v2.

**Not checked.** Visual readability in crowded regions. Automatic layout is occasionally crowded or unusual by drafting standards.

# 6. Benchmark

## 6.1 Splits

The split is by part: all drawings of a part, and its dirty copies, are in the same split. About 10% of parts are in test (clean: 19,953 train, 2,218 test; dirty: 1,965 train, 221 test; extra: 100 test). Test rows carry a canary string so they can be filtered from training corpora.

## 6.2 Statistics

Across the 22,171 clean drawings in `all`, projection is split evenly between first-angle (50.6%, 11,224) and third-angle (49.4%, 10,947). Most sheets (90.4%) carry a border and title block—primarily ISO A4 (50.4%), ANSI A (21.7%), ISO A3 (10.6%), ANSI B (4.2%), and ISO A2 (1.9%), with larger ISO A0–A1 and ANSI C–E sheets accounting for 1.6%—while 9.6% (2,127) are bare drawings without a sheet. On average, each sheet contains 2.25 views and 12.0 dimensions/callouts, paired with a 71.5-line CadQuery script; 24.1% of sheets include a section view, 18.9% include a broken view, and 3.6% include a detail view.

### 6.3 Task and metrics

Task: given the drawing image, output a CadQuery script that builds the part.

- **Execution rate:** share of predicted scripts that run and produce a valid solid.
- **Geometry:** volume IoU and/or Chamfer distance against the reference solid. Because drawings specify first- or third-angle projection, the predicted solid is expected in the corresponding orientation (final alignment protocol to be fixed with VLM baselines).
- **Script-level diff (LLM judge):** when a predicted script follows a similar modeling approach to the reference, an LLM judge can compare scripts directly for fine-grained capability feedback (e.g., matched major dimensions, got two fillets, missed two). When modeling strategies diverge (such as additive vs. subtractive construction), evaluation falls back to geometric metrics.
- **Quick check without geometry:** volume and bounding box against `meta.check`.

Report clean and dirty separately, and by family or complexity.

Additional tasks supported by the annotations include part-family classification, title-block extraction, feature-level dimension grounding, and drawing-to-text description.

### 6.4 Baselines

Zero-shot vision-language model baselines on the clean and dirty test splits are underway and will be added in an upcoming revision (v2).

## 7. Limitations

- All parts are synthetic, in 20 mechanical families (plus the bonus `extra` set). Many (`random`) are feature mixes, not designed parts.
- Single parts only: no assemblies.
- No GD&T or tolerances yet (planned for a future release).
- Threads and involute splines are cosmetic, as in standard CAD practice.
- Automatic layout is mostly clean but sometimes crowded or unusual.
- Synthetic appearance differs from real scans even after restyling.
- The rows are a fixed snapshot; the generator is not released, and nothing promises the drawings can be regenerated. Random seeds are not released.
- Errors will remain. Issues reported on the dataset repository are fixed in later tagged versions, with a changelog.

## 8. Availability

Dataset: `https://huggingface.co/datasets/dattasid/draftforge-cad-engineering-drawings`, CC BY 4.0. Numbers in this paper reflect the v2.0 release; later tagged versions will expand row counts and add further part families (e.g. gears, pulleys, bolts, springs, and sheet-metal brackets). Additional samples for specific families or custom part types can be generated on request.

## 9. Future work

- **GD&T and tolerances.** Adding geometric dimensioning and tolerancing (GD&T) feature control frames, dimensional tolerances, and surface finish callouts.
- **More part families.** Expanding coverage to screws, gears, pulleys, and other common mechanical parts.
- **Assemblies.** Extending from single parts to multi-part assembly drawings with mating constraints and bills of materials.
- **Open parametric feature-tree standard.** An open-source, history-based feature tree with constraints and stable edge/vertex selection would allow models to be exported cleanly to any CAD package rather than relying on CadQuery scripts.
- **Richer evaluation and RL rewards.** Volume IoU is brittle for CAD evaluation and reinforcement learning: a single misread decimal or scale error collapses IoU to near zero even when topology and every other feature are right, while a missing small hole barely moves IoU. Parametric feature-tree comparison, multi-view projection metrics [DrawScore, 2611.24681], and LLM-based script diffing (when construction approaches align, falling back to geometry when they diverge) can provide much more informative feedback.

## References

- [DeepCAD, 2105.09492] Rundi Wu, Chang Xiao, and Changxi Zheng. *DeepCAD: A Deep Generative Network for Computer-Aided Design Models*. arXiv:2105.09492, 2021.
- [Fusion 360 Gallery, 2010.02392] Karl D. D. Willis, Yewen Pu, Jieliang Luo, et al. *Fusion 360 Gallery: A Dataset and Environment for Programmatic CAD Construction from Human Design Sequences*. arXiv:2010.02392, 2020.
- [SketchGraphs, 2007.08506] Ari Seff, Yaniv Ovadia, Wenda Zhou, and Ryan P. Adams. *SketchGraphs: A Large-Scale Dataset for Modeling Relational Geometry in Computer-Aided Design*. arXiv:2007.08506, 2020.
- [Text2CAD, 2409.17106] Mohammad Sadil Khan, Sankalp Sinha, Talha Uddin Sheikh, et al. *Text2CAD: Generating Sequential CAD Models from Beginner-to-Expert Level Text Prompts*. arXiv:2409.17106, 2024.
- [CAD-Recode, 2412.14042] Danila Rukhovich, Elona Dupont, Dimitrios Mallis, et al. *CAD-Recode: Reverse Engineering CAD Code from Point Clouds*. arXiv:2412.14042, 2024.
- [eDOCr, 2023] Javier Villena Toro, Anton Wiberg, and Johan Ölvander. *eDOCr: A tool for extracting information from engineering drawings*. Frontiers in Manufacturing Technology, 2023.
- [Florence-2 drawing extraction, 2411.03707] Muhammad Tayyab Khan, Lequn Chen, Ye Han Ng, et al. *Fine-Tuning Vision-Language Model for Automated Engineering Drawing Information Extraction*. arXiv:2411.03707, 2024.
- [From Drawings to Decisions, 2506.17374] Muhammad Tayyab Khan, Lequn Chen, Zane Yong, et al. *From Drawings to Decisions: A Hybrid Vision-Language Framework for Parsing 2D Engineering Drawings into Structured Manufacturing Knowledge*. arXiv:2506.17374, 2025.

- [CAD2Program, 2412.11892] Xilin Wang, Jia Zheng, Yuanchao Hu, et al. *From 2D CAD Drawings to 3D Parametric Models: A Vision-Language Approach*. arXiv:2412.11892, 2024.
- [ABC, 1812.06216] Sebastian Koch, Albert Matveev, Zhongshi Jiang, et al. *ABC: A Big CAD Model Dataset For Geometric Deep Learning*. arXiv:1812.06216, 2018.
- [CADCodeVerify, 2410.05340] Kamel Alrashedy, Pradyumna Tambwekar, Zulfiqar Zaidi, et al. *Generating CAD Code with Vision-Language Models for 3D Designs*. arXiv:2410.05340, 2024.
- [CAD-Coder, 2505.14646] Anna C. Doris, Md Ferdous Alam, Amin Heyrani Nobari, and Faez Ahmed. *CAD-Coder: An Open-Source Vision-Language Model for Computer-Aided Design Code Generation*. arXiv:2505.14646, 2025.
- [cadrille, 2505.22914] Maksim Kolodiazhnyi, Denis Tarasov, Dmitrii Zhemchuzhnikov, et al. *cadrille: Multi-modal CAD Reconstruction with Reinforcement Learning*. arXiv:2505.22914, 2025.
- [BenchCAD, 2605.10865] Haozhe Zhang, Kaichen Liu, Miaomiao Chen, et al. *BenchCAD: A Comprehensive, Industry-Standard Benchmark for Programmatic CAD*. arXiv:2605.10865, 2026.
- [SPARE3D, 2003.14034] Wenyu Han, Siyuan Xiang, Chenhui Liu, et al. *SPARE3D: A Dataset for SPAtial REasoning on Three-View Line Drawings*. arXiv:2003.14034, 2020.
- [PlankAssembly, 2308.05744] Wentao Hu, Jia Zheng, Zixin Zhang, et al. *PlankAssembly: Robust 3D Reconstruction from Three Orthographic Views with Learnt Shape Programs*. arXiv:2308.05744, 2023.
- [Drawing2CAD, 2508.18733] Feiwei Qin, Shichao Lu, Junhao Hou, et al. *Drawing2CAD: Sequence-to-Sequence Learning for CAD Generation from Vector Drawings*. arXiv:2508.18733, 2025.
- [OrthoLatentCAD, 2611.28646] Xiaolei Zhou, Xinjie Zhu, Chuangjie Fang, et al. *OrthoLatentCAD: Orthographic Spatial Latents for Hand-Drawn CAD Program Generation*. arXiv:2611.28646, 2026.
- [Ortho2CAD, 2607.08891] Aditya Joglekar, Amit Regmi, Kenji Shimada, and Levent Burak Kara. *Ortho2CAD: 3D CAD generation from orthographic drawings using vision language models*. arXiv:2607.08891, 2026.
- [CME-CAD / CADExpert, 2512.23333] Ke Niu, Haiyang Yu, Zhuofan Chen, et al. *CME-CAD: Heterogeneous Collaborative Multi-Expert Reinforcement Learning for CAD Code Generation*. arXiv:2512.23333, 2025.
- [OmniMech, 2608.05539] Taiting Lu, Runze Liu, Ziwei Dong, et al. *OmniMech: All-in-one Multimodal Mechanical Benchmark for 3D Reconstruction*. arXiv:2608.05539, 2026.
- [IterCAD agent, 2606.13368] Tao Hu, Jiaxin Ai, Licheng Wen, et al. *IterCAD: An Iterative Multimodal Agent for Visually-Grounded CAD Generation and Editing*. arXiv:2606.13368, 2026.
- [Blueprint2CAD, 2611.02433] Alexander Valverde, Danny Xie-Li, Zhichao Wang, and Marcos V. Conde. *Blueprint2CAD: Benchmarking Foundation Models on Engineering Drawing-to-CAD Render Correspondence*. arXiv:2611.02433, 2026.
- [Drawing-Recode, 2607.27558] Mingi Kim, Yongjun Kim, and Hyungki Kim. *Drawing-Recode: Annotation Grounding for Parametric CAD Code Generation from Raster 2D CAD Drawings*. arXiv:2607.27558, 2026.
- [PySWBench, 2611.40526] Hui Deng, Sicheng He, Jintao Li, et al. *PySWBench: A Native CAD Generation Benchmark with Agentic Evaluation*. arXiv:2611.40526, 2026.

- [Parametric CAD Bench v3, 2611.02659] Mei Chen, Yu Xia, and Haipeng Mao. *Parametric CAD Bench v3: Evaluating Agentic Parametric CAD Authoring from Text and Engineering Drawings*. arXiv:2611.02659, 2026.
- [CADGenBench] HuggingAI4Engineering. *CADGenBench: Benchmark for CAD generation and editing from engineering drawings*. Hugging Face dataset HuggingAI4Engineering/cadgenbench-data.
- [RealCADBench, 2609.03773] Guanlin Li, Zhichao Huang, Huimu Yu, et al. *RealCADBench: Benchmarking Parametric CAD Modeling from Industrial Design Intents*. arXiv:2609.03773, 2026.
- [Facade AEC layout, 2607.18997] Tianyang Huang, Alessio Lombardi, Ahmed Elnagar, et al. *Benchmarking Deep Learning Approaches for AEC Engineering Drawing Layout Detection and Information Extraction*. arXiv:2607.18997, 2026.
- [What Survives on Real Drawings, 2609.24565] Dmitry Kuklev. *What Survives on Real Drawings: Active Sampling, Connectome Wiring, and Matched Baselines in Architectural Document Vision*. arXiv:2609.24565, 2026.
- [MechVQA, 2605.30794] Qian Kou, Xiaofeng Shi, Yulin Li, et al. *MechVQA: Benchmarking and Enhancing Multimodal LLMs on Comprehensive Mechanical Drawing Understanding*. arXiv:2605.30794, 2026.
- [Deep Vectorization of Technical Drawings, 2003.05471] Vage Egiazarian, Oleg Voynov, Alexey Artemov, et al. *Deep Vectorization of Technical Drawings*. arXiv:2003.05471, 2020.
- [CubiCasa5K, 1904.01920] Ahti Kalervo, Juha Ylioinas, Markus Häikiö, et al. *CubiCasa5K: A Dataset and an Improved Multi-Task Model for Floorplan Image Analysis*. arXiv:1904.01920, 2019.
- [FloorPlanCAD, 2105.07147] Zhiwen Fan, Lingjie Zhu, Honghua Li, et al. *FloorPlanCAD: A Large-Scale CAD Drawing Dataset for Panoptic Symbol Spotting*. arXiv:2105.07147, 2021.
- [ArchCAD-400K, 2503.22346] Ruifeng Luo, Zhengjie Liu, Tianxiao Cheng, et al. *ArchCAD-400K: A Large-Scale CAD drawings Dataset and New Baseline for Panoptic Symbol Spotting*. arXiv:2503.22346, 2025.
- [AECV-Bench, 2601.04819] Aleksei Kondratenko, Mussie Birhane, Houssame E. Hsain, and Guido Maciocci. *AECV-Bench: Benchmarking Multimodal Models on Architectural and Engineering Drawings Understanding*. arXiv:2601.04819, 2026.
- [DrawingVQA, 2607.15418] Yoonhwa Jung, Junryu Fu, and Mani Golparvar-Fard. *DrawingVQA: A Real-World Benchmark for Multi-Depth Visual-Textual Reasoning on Construction Drawings*. arXiv:2607.15418, 2026.
- [CivilCADBench, 2611.28853] Zelin Zheng, Difei Wu, Xinyan Liu, et al. *CivilCADBench: Benchmarking Multimodal LLMs for Understanding, Reconstructing, and Designing Civil Engineering Drawing Sets*. arXiv:2611.28853, 2026.
- [DrawScore, 2611.24681] Haorui Chen, Shiteng Lu, Zhanyu Guo, et al. *DrawScore: Evaluating Generated CAD Models against Engineering Drawings*. arXiv:2611.24681, 2026.

# Appendix A. A full example

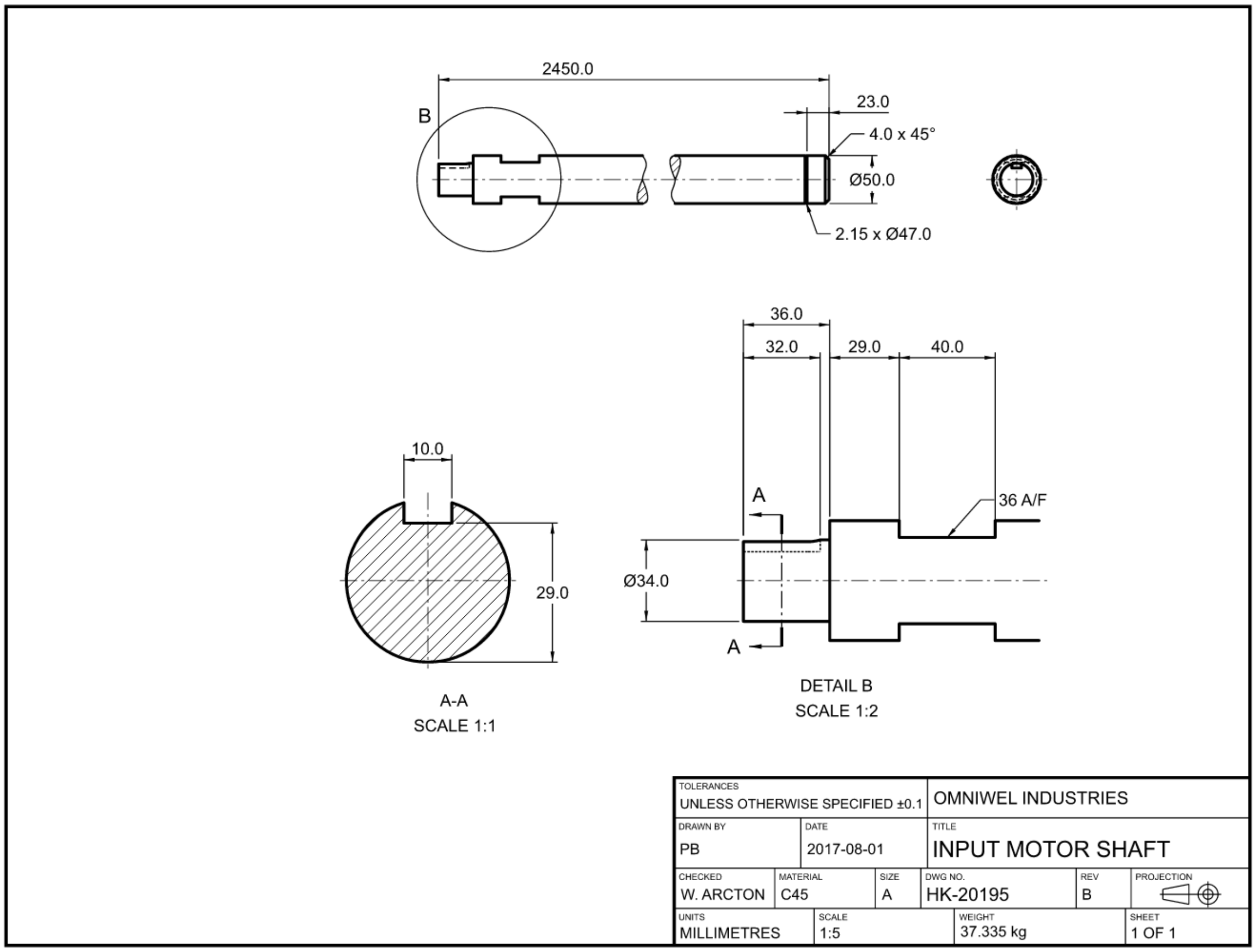

**Figure 4.** Example drawing (`shaft-800258-d0`, `shaft_full` bucket) showing a broken shaft with a stepped end, DIN 6885 keyseat, wrench flats, and a DIN 471 retaining-ring groove, paired with its as-read CadQuery script below.

```python
import math
import cadquery as cq


# round bar: axis along X from x = 0
length = 2450
outer_d = 50

# end 1 (x = 0)
step1_d = 34
step1_len = 36
wrench1_x = step1_len + 29   # wrench flats start, from the end face
wrench1_len = 40
wrench1_af = 36   # across flats
key1_w = 10   # keyseat (DIN 6885), open at the end face, on top (+Z)
key1_depth = step1_d - 29   # t1, into the shaft
key1_len = 32   # from the end face
```

```python
# end 2 (x = length)
chamfer2 = 4   # x 45°
groove2_x = 23   # retaining-ring groove (DIN 471): near flank from the end face
groove2_w = 2.15
groove2_d = 47   # groove Ø

# half profile on the XZ plane (x along the axis, up = radius), revolved about the X axis
result = (
    cq.Workplane("XZ")
    .moveTo(0, 0)
    .lineTo(0, step1_d / 2)
    .lineTo(step1_len, step1_d / 2)
    .lineTo(step1_len, outer_d / 2)
    .lineTo(length - groove2_x - groove2_w, outer_d / 2)
    .lineTo(length - groove2_x - groove2_w, groove2_d / 2)
    .lineTo(length - groove2_x, groove2_d / 2)
    .lineTo(length - groove2_x, outer_d / 2)
    .lineTo(length - chamfer2, outer_d / 2)
    .lineTo(length, outer_d / 2 - chamfer2)
    .lineTo(length, 0)
    .close()
    .revolve(360, (0, 0, 0), (1, 0, 0))
)
# end 1: keyseat on top, open at the end face
result = result.cut(
    cq.Workplane("XY")
    .workplane(offset=step1_d / 2 - key1_depth)
    .center(0, 0)
    .slot2D(2 * key1_len, key1_w)
    .extrude(key1_depth + 1)
)
# end 1: wrench flats (top and bottom)
for z in (wrench1_af / 2, -wrench1_af / 2 - outer_d):
    result = result.cut(
        cq.Workplane("XY")
        .box(wrench1_len, outer_d, outer_d, centered=(False, True, False))
        .translate((wrench1_x, 0, z))
    )
```